\documentclass[10pt,twocolumn,letterpaper]{article}

\usepackage[pagenumbers]{cvpr} 

\usepackage{amsmath}
\usepackage{graphicx}
\usepackage{pifont}
\usepackage{float}  
\usepackage{colortbl}  
\newcommand{\cmark}{\ding{51}}
\newcommand{\xmark}{\ding{55}}

\definecolor{cvprblue}{rgb}{0.21,0.49,0.74}
\usepackage[pagebackref,breaklinks,colorlinks,allcolors=cvprblue]{hyperref}

\def\confName{CVPR}
\def\confYear{2027}

\title{GeoFirst: Learning World-Consistent Geometry for Robust Robot Manipulation}

\author{
Hongxiao Yu$^{1,3}$ \qquad Tianyi Yan$^{2}$ \qquad Zhenxin Zhu$^{3}$ \qquad Bing Wang$^{3}$\textsuperscript{$\ddagger$} \\
Guang Chen$^{3}$ \qquad Hangjun Ye$^{3}$ \qquad Lue Fan$^{1}$\textsuperscript{$^*$} \qquad Zhaoxiang Zhang$^{1}$\textsuperscript{$^*$}\\
\\
$^{1}$Institute of Automation, Chinese Academy of Sciences \\
$^{2}$University of Macau \qquad $^{3}$Xiaomi Communications Co Ltd \\[3pt]
\makebox[\linewidth]{\small
$^*$ Corresponding authors.
}
\\[2pt]
\makebox[\linewidth]{\small
$\ddagger$ Project lead.
}
}

\begin{document}
\maketitle

\begin{abstract}
World-action models (WAMs) have shown promise for embodied intelligence, but their core value lies in the latent representations learned through prediction rather than explicit future imagination. Existing WAMs rely on RGB video prediction, which lacks 3D geometric structure, while depth-based approaches treat depth as an auxiliary task from limited viewpoints---yielding representations that lack cross-view consistency and degrade under observation perturbations. We present \textbf{GC-WAM} (Geometry Consistent World-Action Model), which replaces RGB video prediction with metric depth prediction as the primary future-state supervision signal, encouraging the video foundation model to learn geometry-grounded latent representations rather than appearance-centric ones. GC-WAM introduces per-view depth normalization to preserve geometric detail across camera views, cross-view world consistency via an InfoNCE-based loss for viewpoint-invariant representations, and a geometry-first curriculum that first learns geometry then jointly learns geometry and action. Experiments on LIBERO Plus show that GC-WAM achieves \textbf{79.7\%} average success rate (\textbf{+29.8 pp} over the RGB baseline) and \textbf{82.3\%} with embodied pre-training, and reaches \textbf{85.4\%} Clean2Clean on RobotTwin; controlled analyses show that frozen-feature geometry readouts track policy success and that the gains stem primarily from our objective design rather than pretraining initialization. \textbf{Different Views, Same World.}
\end{abstract}

\section{Introduction}

World-action models (WAMs)~\citep{yuan2026fast,yang20264d,li2026wam4d} 
jointly learn future observation prediction and action generation, bringing video-model priors to robot control.
Recent work~\citep{yuan2026fast,dyna22026} show that predictive training can benefit policies that generate actions without synthesizing future video at deployment.
For manipulation, where object geometry, contact surfaces, and spatial relationships matter, we ask: \emph{do existing predictive objectives learn sufficiently accessible 3D information, and does that information remain useful when the viewpoint changes?}

\begin{figure*}[t]
    \centering
    \includegraphics[width=0.9\linewidth]{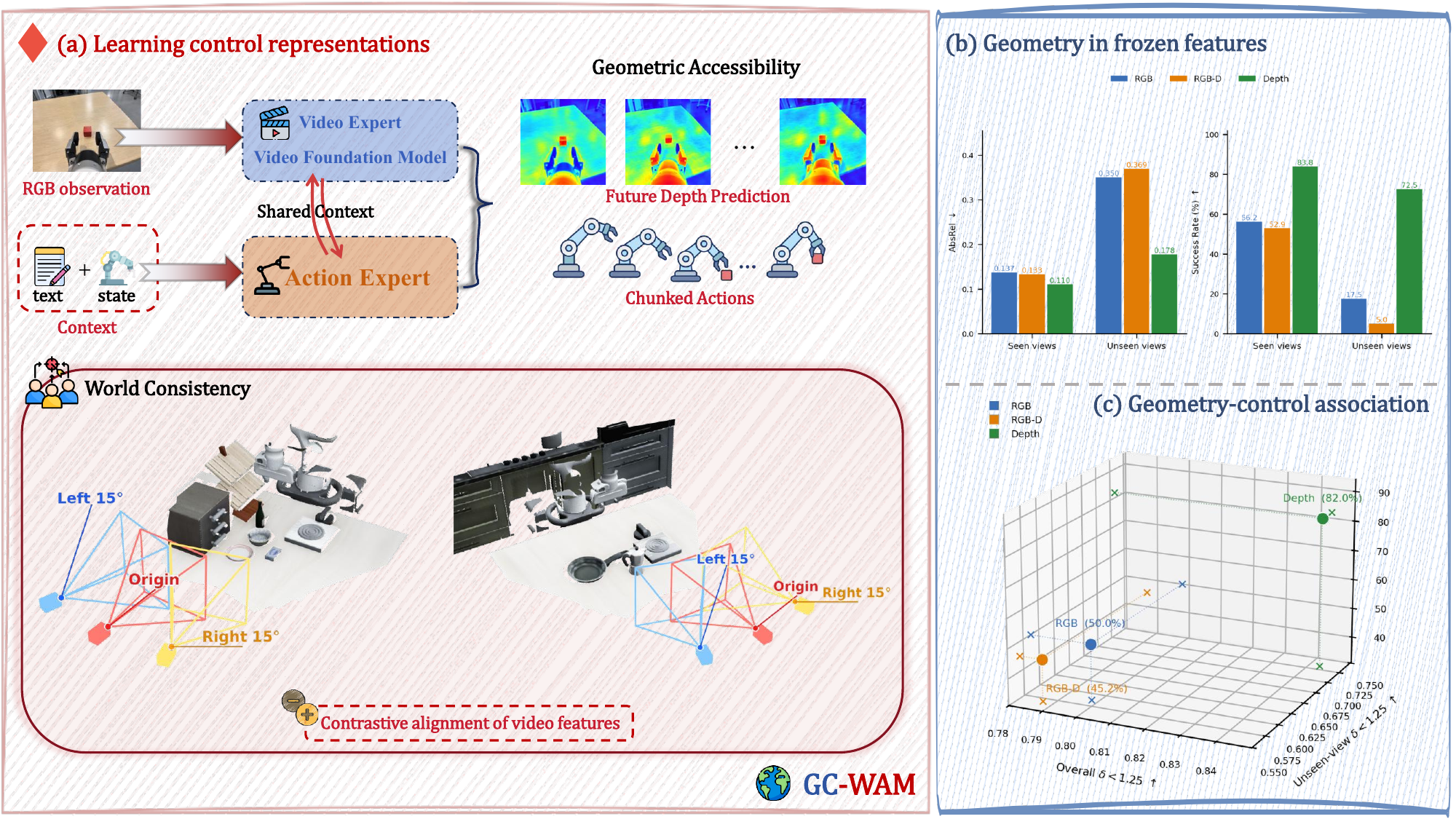}
    \caption{\textbf{(a)} Overview of GC-WAM: given a single RGB observation and a language instruction, the model jointly predicts future depth video and action trajectories, with cross-view world consistency enforcing viewpoint-invariant representations.
    \textbf{(b)} \textbf{Geometry in frozen features}: depth-probe readouts of frozen features across prediction objectives (RGB / RGB-D / Depth) on seen and unseen views.
    \textbf{(c)} \textbf{Geometry-control association}: each measured policy is positioned by its probe accuracy (overall and cross-view $\delta{<}1.25$) and its success rate---policies with more accessible geometry achieve higher success. All probe and success-rate numbers in \textbf{(b,c)} are measured on our LIBERO-Plus-250 validation subset.}
    \label{fig:depth_vs_sr}
\end{figure*}

We investigate this question through a controlled study of frozen features, comparing RGB, RGB-D, and depth prediction under matched backbones, data, and camera augmentation, and examining the effect of cross-view consistency. 
We examine two aspects of representation quality. First, RGB-predictive Fast-WAM features yield weaker geometry readouts than geometry-supervised variants, indicating that RGB prediction alone leaves relevant 3D information less accessible.
Recent methods introduce geometric information through future-depth supervision in WAM4D~\citep{li2026wam4d}, trajectory-field distillation in 4D-WAM~\citep{yang20264d}, or a geometric foundation backbone in GAM~\citep{han2026geometric}.
Second, RGB-D supervision improves in-view geometric performance, but substantial deficits remain under unseen camera poses. Even at comparable in-view depth-prediction quality, GC-WAM yields stronger geometric readouts and more reliable cross-view correspondences. 
These observations motivate a distinction between predicting per-view depth and learning geometry that generalizes across views. Among variants that predict future depth, we additionally relate depth accuracy, frozen-feature geometry, and policy performance. 
Across these controlled variants, lower depth-prediction error and stronger geometric readouts and correspondence scores are associated with higher policy success, particularly under camera perturbations (see~\cref{fig:depth_vs_sr}).

These diagnostics motivate two complementary properties of representations for robust control. First, \emph{geometric accessibility}: task-relevant 3D structure should be readily recoverable from the features available to the action head, addressing the limited geometric readout of RGB-predictive features. Second, \emph{world consistency}: local descriptors of the same physical surface point should remain matchable across viewpoints, while retaining each view's spatial layout. As in binocular correspondence, this property connects different projections of the same surface and addresses the cross-view gap left by per-view depth supervision. Together, these properties guide both the geometric content of control representations and their correspondence across observations.

To learn representations with these properties, we present \textbf{GC-WAM} (Geometry Consistent World-Action Model), a world-action model that embodies this principle through native 3D world modeling. GC-WAM replaces RGB video prediction with \textbf{metric depth prediction} as the primary future-state supervision signal, leveraging the video foundation model's generative capacity to \textbf{lift 2D RGB observations into 3D depth representations}. By training the video diffusion transformer to generate future depth frames, the prediction objective encourages its latent representations to encode 3D spatial structure rather than surface appearance, yielding a richer, \textbf{geometry-grounded} latent space that the action expert can exploit. Furthermore, we introduce a \textbf{cross-view world consistency} objective using an InfoNCE-based geometric consistency loss between different viewpoints, and a \textbf{geometry-first curriculum} with two-stage training---first learning geometry alone, then jointly learning geometry and action---to stabilize the emergence of robust 3D representations.

Our contributions are as follows:
\begin{itemize}
    \item We present a controlled study of predictive supervision in WAMs, examining the geometric accessibility of frozen features, their consistency across viewpoints, and their association with policy performance.
    \item We introduce GC-WAM, which combines future-depth prediction with bidirectional, calibration-guided alignment of corresponding local features. These objectives shape
    the video representations used for control while retaining RGB-to-action deployment without future-depth generation.


    \item We propose a representation-level constraint using an InfoNCE-based geometric consistency loss between different viewpoints of the same scene, encouraging the world model to learn viewpoint-invariant geometric representations.
    \item We develop a geometry-first, two-stage training scheme
    that first optimizes depth prediction and cross-view
    consistency with the action expert frozen, then jointly
    optimizes geometry and action while retaining both geometric
    objectives.
\end{itemize}

We evaluate GC-WAM on the LIBERO Plus benchmark and RobotTwin, demonstrating that it achieves a \textbf{79.7\%} average success rate on LIBERO Plus, representing a \textbf{+29.8 pp} improvement over the RGB baseline across all seven challenge dimensions, and \textbf{85.4\%} under Clean2Clean evaluation on RobotTwin.


\section{Related Works}

\subsection{World Models for Robot Manipulation}

World models have emerged as a promising paradigm for robot learning, enabling agents to predict future states and plan actions in learned dynamics models. Early work in this direction includes Dreamer~\citep{hafner2019dream}, which learns a latent dynamics model for model-based reinforcement learning, and TD-MPC~\citep{hansen2022temporal}, which combines temporal difference learning with model predictive control. More recently, world-action models (WAMs) have been proposed to jointly learn world dynamics and action prediction in a unified framework. Fast-WAM~\citep{yuan2026fast} demonstrates that the core value of WAMs lies not in explicit future imagination at inference time, but in the robust latent representations learned during training through the prediction task itself. Subsequent works such as 4D-WAM~\citep{yang20264d}, GAM~\citep{han2026geometric}, and VGA~\citep{song2026robotic} have explored various architectural improvements and training strategies to enhance the quality of learned representations. Our work builds upon this line of research by introducing \textbf{Geometry Consistent World-Action Model (GC-WAM)}, which emphasizes learning viewpoint-invariant representations that capture the intrinsic dynamics of the physical world.

\subsection{Depth-based Representations for Manipulation}

Depth information has been widely used in robotic manipulation to provide geometric understanding of the scene. Prior works have incorporated depth or RGB-D observations into robotic perception systems, using them for open-set 3D spatial reasoning~\citep{jatavallabhula2023conceptfusion}, object pose estimation and tracking~\citep{wen2024foundationpose}, and grasp perception~\citep{fang2023anygrasp}. However, these approaches use depth as an input to downstream perception systems, rather than as the primary future-state prediction target of a world model. In contrast, our work proposes to use metric depth prediction as the \textbf{future-state supervision signal} for the world model, replacing RGB video prediction entirely. Unlike recent world-action models that treat depth as an auxiliary signal alongside RGB reconstruction~\citep{li2026wam4d,yang20264d,han2026geometric}, we further enforce cross-view consistency (\cref{sec:methods}) so that the learned geometry generalizes across views. This design choice encourages the video expert to learn 3D-aware latent representations that explicitly encode scene geometry, providing a more robust foundation for action prediction. Our experiments demonstrate that this depth-first approach yields significant improvements over RGB-based baselines across multiple benchmark dimensions.

\subsection{Viewpoint-Invariant Representation Learning}

Learning representations that are robust to viewpoint changes is a fundamental challenge in computer vision and robotics. Prior works have explored various approaches to achieve viewpoint invariance, including contrastive learning~\citep{chen2020simple}, view-conditioned representation learning~\citep{wang2026rayvit}, and zero-shot novel view synthesis for policy learning~\citep{tian2024view}. In the context of robotic manipulation, viewpoint robustness is particularly important as robots must operate from diverse camera perspectives in real-world environments. Recent works such as AnyCamVLA~\citep{heo2026anycamvla} have specifically addressed zero-shot camera adaptation for vision-language-action models. The LIBERO Plus Benchmark~\citep{fei2025libero} evaluates this capability through its Camera dimension, which tests robustness to unseen viewpoint variations. Our work contributes to this direction by encouraging viewpoint-invariant representations through both multi-view supervision and representation-level consistency objectives, as detailed in~\cref{sec:approach}.

\begin{figure*}[t]
    \centering
    \includegraphics[width=0.9\linewidth]{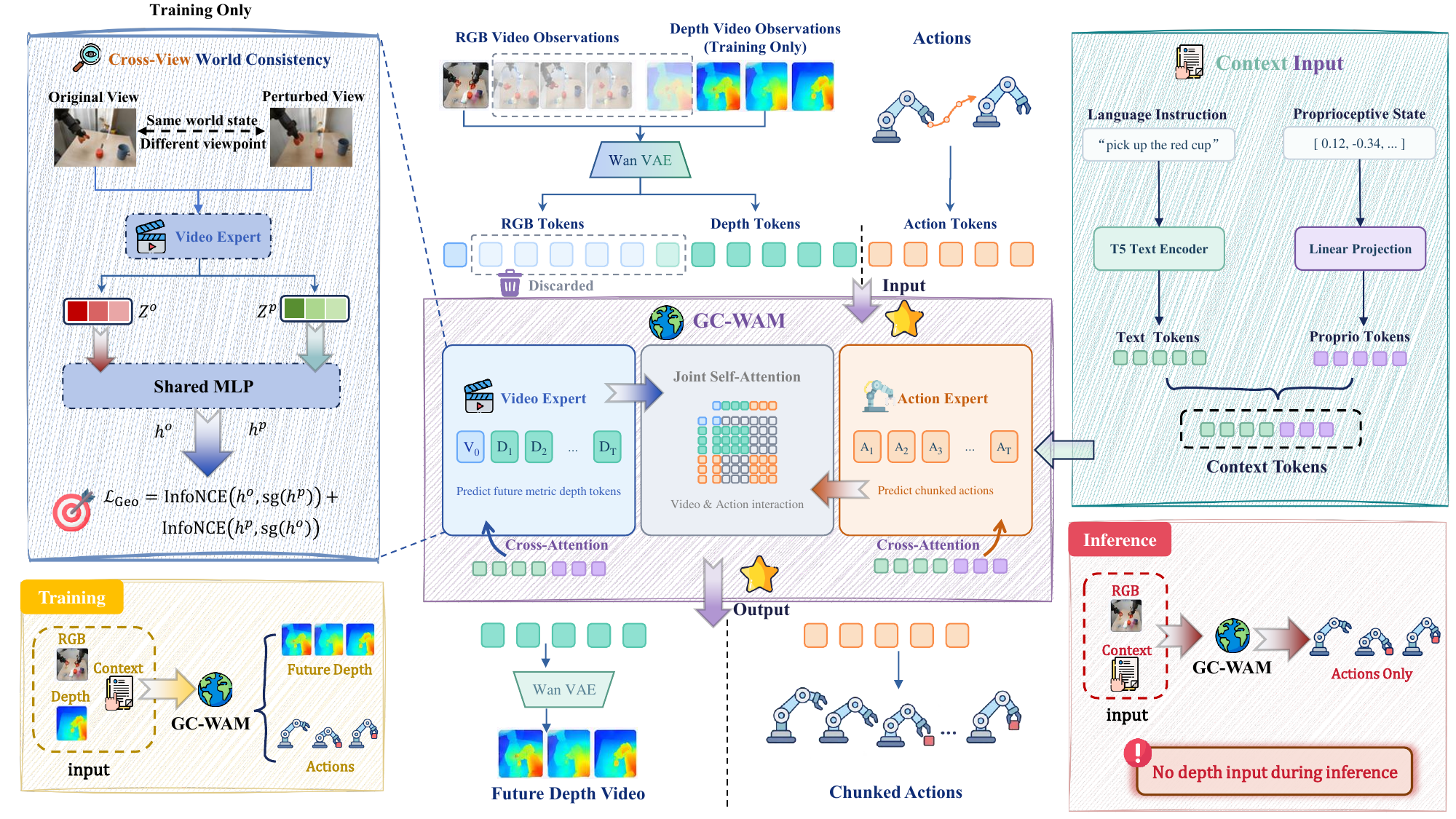}
    \caption{Overview of GC-WAM architecture. The model takes a single RGB first-frame observation and a language instruction as input, and jointly predicts future depth video frames and action trajectories through a Mixture-of-Transformers backbone.}
    \label{fig:model_structure}
\end{figure*}


\section{Methods}
\label{sec:methods}

We present \textbf{GC-WAM} (Geometry Consistent World-Action Model), a world-action model that learns \textbf{world-consistent geometric representations} for robust robot manipulation. We begin with a formal problem definition in~\cref{sec:preliminary}, analyze the limitations of existing formulations, and introduce our improved design. We then detail the GC-WAM architecture in~\cref{sec:approach} and describe training and inference in~\cref{sec:train_infer}.

\subsection{Preliminary}
\label{sec:preliminary}

\paragraph{World-Action Models (WAMs).}
A world-action model (WAM)~\citep{yuan2026fast,yang20264d,li2026wam4d} jointly learns visual dynamics and robot actions in a unified framework. Formally, given an initial RGB observation $o_0 \in \mathbb{R}^{H \times W \times 3}$ and a language instruction $\ell$, a WAM parameterized by $\theta$ learns a joint mapping (\cref{eq:wam_def}):
\begin{equation}
    \mathcal{M}_\theta: (o_0, \ell) \longrightarrow (\hat{V}_{1:T},\; \hat{A}_{1:T}),
    \label{eq:wam_def}
\end{equation}
where $\hat{V}_{1:T} = \{\hat{v}_1, \ldots, \hat{v}_T\}$ is a predicted future video rollout of length $T$ representing the visual evolution of the scene, and $\hat{A}_{1:T} = \{\hat{a}_1, \ldots, \hat{a}_T\}$ is a chunked action trajectory for the robot to execute. The two prediction targets are handled by separate expert modules that interact through joint self-attention, enabling the visual dynamics prediction to inform action prediction via shared latent representations. As argued by~\citet{yuan2026fast}, the core value of WAMs lies not in the explicit video rollout at inference time, but in the \textbf{latent representations learned through the prediction task itself}.

\paragraph{Limitations and our formulation.}
Existing WAMs~\citep{yuan2026fast,yang20264d,li2026wam4d} predict future frames in RGB space ($\hat{v}_t \in \mathbb{R}^{H \times W \times 3}$), which has two key limitations: (1)~RGB supervision encourages \emph{appearance-centric} representations (textures, lighting) rather than the \emph{geometric} structure (3D shape, spatial relationships) critical for manipulation; and (2)~there is no mechanism to enforce \textbf{cross-view consistency}: the principle that different observations $x^{v_1}, x^{v_2}$ of the same world state should yield similar representations $\mathbf{z}^{v_1} \approx \mathbf{z}^{v_2}$.

We address both issues by replacing the RGB rollout with a \textbf{metric depth} rollout and adding a cross-view consistency objective. Our GC-WAM learns (\cref{eq:gcwam_def}):
\begin{equation}
    \mathcal{M}_\theta: (o_0, \ell) \longrightarrow (\hat{D}_{1:T},\; \hat{A}_{1:T}),
    \label{eq:gcwam_def}
\end{equation}
where $\hat{D}_{1:T} = \{\hat{d}_1, \ldots, \hat{d}_T\}$ with $\hat{d}_t \in \mathbb{R}^{H \times W}$ is a predicted future metric depth map. Depth supervision naturally encodes \textbf{future dynamics}---how 3D spatial structure evolves---in a texture-agnostic manner, yielding geometry-grounded latent representations. The overall objective is (\cref{eq:objective}):
\begin{multline}
    \min_{\theta} \underbrace{\mathcal{L}_{\text{depth}}(\hat{D}_{1:T}, D_{1:T})}_{\text{depth prediction}} \\
    + \lambda_{\text{action}} \, \underbrace{\mathcal{L}_{\text{action}}(\hat{A}_{1:T}, A_{1:T})}_{\text{action prediction}} \\
    + \lambda_{\text{Geo}} \, \underbrace{\mathcal{L}_{\text{Geo}}({z}^o, z^p)}_{\text{cross-view consistency}},
    \label{eq:objective}
\end{multline}
where $D_{1:T}$ denotes ground-truth depth, $\mathbf{z}^o$ and $\mathbf{z}^p$ are latent representations from different viewpoints of the same scene, and $\lambda_{\text{action}}$, $\lambda_{\text{Geo}}$ are loss weights. We detail each component below.

\subsection{GC-WAM: Geometry Consistent World-Action Model}
\label{sec:approach}

We now describe our approach to achieve the above objective. As illustrated in~\cref{fig:model_structure}, GC-WAM is a single unified transformer that, conditioned on a single RGB first-frame observation and a language instruction, jointly denoises a future depth-video rollout and the corresponding chunked action trajectory.



\subsubsection{Future-Depth Predictive Learning}
\label{sec:depth_repr}
We replace the video branch's future RGB targets with metric-depth-derived targets. Predicting their evolution supplies an appearance-reduced learning signal for visible scene geometry.
The RGB observation remains the conditioning input, so depth serves as a training target rather than a required sensor modality at deployment.
\paragraph{Per-view depth encoding.}
To accommodate different depth distributions across cameras, we normalize metric depth $d$ with fixed camera-specific parameters (\cref{eq:log_median}):
\begin{equation}
    u_k(d)=\operatorname{clip}\!\left(
        \alpha_k\log\left(1+\frac{d}{m_k}\right),\,0,\,1
    \right),
    \label{eq:log_median}
\end{equation}
where $k$ indexes the camera stream and $m_k$ is a reference depth in meters. We use $(\alpha_k,m_k)=(1.0,1.0\,\mathrm{m})$ for the agent camera and $(0.9,0.2\,\mathrm{m})$ for the wrist camera.

\paragraph{Channel replication.}
We replicate $u_k$ across three channels and rescale it to $[-1,1]$ to match the video VAE input format. The depth sequence is VAE-encoded, and its first latent slot is replaced by the independently encoded current RGB observation. This conditioning slot remains clean and is excluded from the depth prediction loss. The scalar normalization has an analytical inverse within its unsaturated range, but clipping and VAE reconstruction preclude exact metric-depth recovery.

\paragraph{Predictive objectives.}
Both experts are trained with flow matching. Let $x_0^D$ denote the clean future-depth latents and $x_0^A$ the normalized action chunk. For modality $m\in\{D,A\}$, Gaussian noise $\epsilon^m$ and noise level $\sigma_m$ define
\begin{equation}
    x_{\sigma_m}^m=(1-\sigma_m)x_0^m+\sigma_m\epsilon^m.
    \label{eq:flow_interpolation}
\end{equation}
The experts predict the corresponding velocity targets (\cref{eq:predictive_losses}):
\begin{equation}
    \mathcal L_m
    =\mathbb E\!\left[
        w_m(\sigma_m)
        \left\|v_\theta^m(\mathcal X_\sigma,c_0)
        -(\epsilon^m-x_0^m)\right\|_{\mathrm{valid}}^2
    \right],
    \label{eq:predictive_losses}
\end{equation}
where $\mathcal X_\sigma$ contains the noisy depth and action sequences and their noise levels, $w_m$ is the scheduler's timestep weighting, and the squared error is averaged over valid prediction elements. We write $\mathcal L_{\mathrm{depth}}=\mathcal L_D$ and $\mathcal L_{\mathrm{action}}=\mathcal L_A$. The depth objective is evaluated in VAE latent space, rather than as a direct regression loss on decoded metric-depth images.

\subsubsection{Cross-View World Consistency}
\label{sec:world_consistency}


Per-view depth prediction does not directly specify how features should relate across cameras. We define \emph{world consistency} through local geometric correspondences: descriptors of the same scene point should align across viewpoints, while each view retains its spatial layout.

\paragraph{Paired observations and features.}
We construct paired training sequences by rendering the same demonstration states at the original and perturbed agent-camera poses. Each sample uses one perturbed view from the left/right camera perturbations. Reprojection establishes feature correspondences between these observations; it is not used to synthesize the target RGB image. We run the paired sequences through the shared MoT with matched noise realizations and diffusion timesteps, and extract final-block video features. Denote the agent-camera token maps by $Z^v\in\mathbb R^{T_{\mathrm{lat}}\times S\times C}$ for $v\in\{o,p\}$, where $S$ indexes spatial tokens and the batch dimension is omitted. Importantly, we apply geometric consistency only on the first-frame tokens ($t{=}0$), i.e., the current observation, rather than on future depth-prediction tokens ($t{>}0$).

\paragraph{Geometric correspondence.}
For a source view $v$ and target view $w$, let $r_i$ be the image coordinate of source token $i$. Source metric depth and camera calibration give
\begin{equation}
    q_{t,i}^{v\to w}
    =\pi_w\!\left(
        T_{w\leftarrow v}\,
        \pi_v^{-1}\big(r_i,D_t^v(r_i)\big)
    \right),
    \label{eq:geometric_correspondence}
\end{equation}
where $\pi_v^{-1}$ back-projects a pixel and its depth using the source intrinsics, $T_{w\leftarrow v}$ transforms the resulting point between camera coordinates, and $\pi_w$ projects it into the target view. Here, $D_t^v$ is the metric-depth frame associated with latent time index $t$. We map $q_{t,i}^{v\to w}$ to the target token grid and bilinearly sample its feature. The valid set $\mathcal V_t^{v\to w}$ excludes invalid or out-of-range source depths, points behind the target camera, and projections outside the target image or token grid. These geometric validity checks do not include an explicit target-depth occlusion test.

\paragraph{Consistency objectives.}
A shared linear projection $g_\phi:\mathbb R^C\to\mathbb R^{d_c}$ produces contrastive descriptors, where $d_c$ denotes the descriptor dimension. With $\operatorname{norm}$ denoting L2 normalization, we define (\cref{eq:geo_consistency_objectives})
\begin{multline}
    a_{t,i}^{v}
    =\operatorname{norm}\big(g_\phi(Z_{t,i}^{v})\big),\\
    b_{t,i}^{v\to w}
    =\operatorname{norm}\!\left(g_\phi\!\left(
        \operatorname{sg}\!\left[
            \operatorname{Bilinear}(Z_t^w,q_{t,i}^{v\to w})
        \right]
    \right)\right),\\[2pt]
    \ell_{t,i}^{v\to w}
    =-\log\frac{
        \exp\big((a_{t,i}^{v})^\top b_{t,i}^{v\to w}/\tau\big)
    }{
        \sum_{j\in\mathcal V_t^{v\to w}}
        \exp\big((a_{t,i}^{v})^\top b_{t,j}^{v\to w}/\tau\big)
    },\\[2pt]
    \mathcal L_{\mathrm{Geo}}
    =\mathcal L_{o\to p}+\mathcal L_{p\to o}.
    \label{eq:geo_consistency_objectives}
\end{multline}
The stop-gradient operator acts on the sampled target feature before projection; the shared projection remains trainable from both descriptor branches. For each valid source token, where $\tau=0.1$, the positive is the geometrically matched target descriptor; negatives are the descriptors sampled at the other valid reprojected locations in the same sequence and timestep. We use $d_c=128$ throughout our main results (\cref{tab:libero_results}), and ablate $d_c\in\{64,128\}$ in \cref{tab:ablation_geo}. We compute $\mathcal L_{v\to w}$ by averaging over valid anchors at $t{=}0$ across the batch, and apply the constraint in both directions.
Each direction uses its own source-view depth and validity set. Both backbone passes retain gradients for their anchor descriptors; stopping gradients through the target features is specific to each directional term. Thus, both views contribute backbone gradients through their respective anchor roles.





\subsection{Geometry-First Two-Stage Training}
\label{sec:two_stage}
\label{sec:train_infer}

Our curriculum separates geometric representation learning from subsequent joint adaptation to control. \textbf{Stage~1} supervises only the video expert---future-depth prediction, together with cross-view geometric consistency when enabled---\emph{without action supervision}; \textbf{Stage~2} adds action supervision while retaining both geometric objectives. When the consistency objective is used, it is active in both stages.

\paragraph{Stage~1: geometry-first representation learning.}
We train the model with paired original/perturbed multi-view observations, applying the video (future-depth) supervision on each view and enforcing cross-view geometric consistency:
\begin{equation}
    \mathcal L_{\mathrm{1}}
    =\mathcal L_{\mathrm{depth}}
    +\lambda_{\mathrm{Geo}}\mathcal L_{\mathrm{Geo}}.
    \label{eq:stage_one}
\end{equation}
Both geometric objectives are active throughout this stage, and no action prediction loss is applied.

\paragraph{Stage~2: joint geometry--action learning.}
Starting from Stage~1, we enable action supervision and jointly optimize both experts and the projection head:
\begin{equation}
    \mathcal L_{\mathrm{2}}
    =\mathcal L_{\mathrm{1}}
    +\lambda_{\mathrm{action}}\mathcal L_{\mathrm{action}},
    \label{eq:joint_loss}
\end{equation}
We use $\lambda_{\mathrm{action}}=1.0$ and keep $\lambda_{\mathrm{Geo}}=0.1$ in both stages. \textbf{By default}, we apply the depth prediction loss $\mathcal L_{\mathrm{depth}}$ to both the original-view sequence and one randomly sampled perturbed-view sequence (left/right) per demonstration; when action supervision is enabled (Stage~2), we also apply $\mathcal L_{\mathrm{action}}$ on both views. Meanwhile, the geometric objective aligns their representations via bidirectional correspondences.

\paragraph{Implementation details.}
We follow Fast-WAM~\citep{yuan2026fast} for the overall training setup: the optimizer and learning-rate schedule are kept consistent with Fast-WAM. The video expert is initialized from the Wan2.2-TI2V-5B video foundation model, and the action expert from the interpolated action weights adopted in Fast-WAM. The only exception is the shared linear projection $g_\phi$ used by the geometric consistency objective, which is randomly initialized.


\section{Experiments}
\label{sec:experiments}

We evaluate GC-WAM on \textbf{LIBERO Origin}~\citep{libero} and \textbf{LIBERO Plus}~\citep{fei2025libero}; the latter spans seven perturbation dimensions (layout, camera, robot, language, light, background, sensor noise) and tests robustness to diverse visual and structural shifts.

\subsection{Baselines}
\label{sec:exp_baselines}

We compare against \textbf{Fast-WAM}~\citep{yuan2026fast}, which jointly predicts future RGB frames and actions: we cite its reported LIBERO Origin numbers, evaluate its public checkpoint on LIBERO Plus with our pipeline, and re-train it on RobotTwin (Clean2Clean/Clean2Random), which it does not report. All methods share the same data splits. \cmark\ in tables denotes variants with embodied pre-training, which each method obtains in its own way; for GC-WAM, we initialize the video DiT from the open-sourced OpenWAM-Alpha weights~\citep{wang2026openwam}, whose capabilities transfer to our setting despite a different masking scheme.

\subsection{Main Results}
\label{sec:main_results}

\subsubsection{LIBERO Results}
\label{sec:libero_results}

\textbf{Unless otherwise noted, all main results use our default configuration with cross-view world consistency ($d_c{=}128$):} video (depth) and action objectives are supervised on the original view and one randomly sampled perturbed view, with the bidirectional geometric consistency loss between them (\cref{sec:world_consistency}). On LIBERO Origin, GC-WAM reaches \textbf{98.5\%} from scratch and \textbf{98.4\%} with pre-training. On the more challenging LIBERO Plus, it improves over the RGB baseline by \textbf{+29.8\,pp}, with the best \textbf{Layout} (\textbf{83.7}/\textbf{84.3}) and the best from-scratch average (\textbf{79.7}); it trails GAM on Camera (70.9 vs.\ 83.1), which inherits multi-view geometric priors from its 3D reconstruction backbone, whereas we learn view robustness purely from consistency. With OpenWAM-Alpha pre-training, GC-WAM reaches \textbf{82.3}, second only to GAM, improving \textbf{Robot} (\textbf{+17.1\,pp}), \textbf{Background} (\textbf{+11.8\,pp}), and \textbf{Light} (\textbf{+4.4\,pp}) while slightly regressing on \textbf{Camera} (\textbf{$-$7.6\,pp}) and \textbf{Sensor} (\textbf{$-$5.6\,pp}). The gain stems mainly from our design, not the initialization: controlling the recipe (identical data, steps, and hyper-parameters), the initialization alone adds merely \textbf{+1.0\,pp} to our base configuration (M0 in \cref{tab:ablation_geo}: \textbf{75.0} $\to$ \textbf{76.0}), whereas our full design extracts \textbf{+6.3\,pp} from the same initialization (\textbf{76.0} $\to$ \textbf{82.3}) and \textbf{+4.7\,pp} from scratch (\textbf{75.0} $\to$ \textbf{79.7}). The full recipe also surpasses the zero-shot OpenWAM-Alpha policy by \textbf{+13.1\,pp} (\textbf{69.2} $\to$ \textbf{82.3}) with a more balanced profile (its \textbf{Camera}/\textbf{Sensor} collapse to \textbf{33.8}/\textbf{39.8}); given its limited single-arm pretraining data~\citep{wang2026openwam} and stronger dual-arm RobotTwin results (\cref{tab:robotwin_overall}), we view these comparisons as added value on top of strong initialization rather than overall superiority.
Grouping the seven dimensions into \textbf{Spatial Geometry} (Layout/Camera/Robot), \textbf{Visual Appearance} (Light/Background/Sensor), and \textbf{Language} reveals that two-stage training is crucial for geometric robustness and that our full model further improves both appearance and geometry.

\begin{table*}[t]
\caption{Results on \textbf{LIBERO Origin}~\citep{libero} and \textbf{LIBERO Plus}~\citep{fei2025libero} (\% success rate). \textbf{Bold} indicates the best performance within each benchmark; \underline{underlined} indicates the second best. \textbf{Avg.} denotes the average over the four Origin suites and the weighted average over the seven Plus dimensions. ``--'': not evaluated. OpenWAM-Alpha provides the initialization for our embodied-pretrained variant; its results are taken from \citet{wang2026openwam}.}
\label{tab:libero_results}
\begin{center}
\footnotesize
\resizebox{\linewidth}{!}{
\begin{tabular}{l|c|c c c c|c|c c c c c c c|c}
\toprule
& & \multicolumn{5}{c|}{\textbf{LIBERO Origin}} & \multicolumn{8}{c}{\textbf{LIBERO Plus}} \\
\cmidrule(lr){3-7}\cmidrule(l){8-15}
\textbf{Model} & \textbf{Embodied PT.} & \textbf{Spatial} & \textbf{Object} & \textbf{Goal} & \textbf{Long} & \textbf{Avg.} & \textbf{Layout} & \textbf{Camera} & \textbf{Robot} & \textbf{Language} & \textbf{Light} & \textbf{Background} & \textbf{Sensor} & \textbf{Avg.} \\
\midrule
\textit{VLA-based} \\
X-VLA~\citep{zheng2026x} & \cmark & 98.2 & 98.6 & 97.8 & 97.6 & 98.1 & \multicolumn{8}{c}{--} \\
WorldVLA~\citep{cen2025worldvla} & \cmark & 87.6 & 96.2 & 83.4 & 60.0 & 81.8 & \multicolumn{8}{c}{--} \\
SpatialVLA~\citep{qu2025spatialvla} & \cmark & 88.2 & 89.9 & 78.6 & 55.5 & 78.1 & \multicolumn{8}{c}{--} \\
$\pi_{0.5}$~\citep{intelligence2025pi_} & \cmark & 98.8 & 98.2 & 98.0 & 92.4 & 96.9 & \multicolumn{8}{c}{--} \\
GeoVLA~\citep{sun2025geovla} & \xmark & 98.4 & 99.0 & 96.6 & 96.6 & 97.7 & \multicolumn{8}{c}{--} \\
GeoAwareVLA~\citep{abouzeid2025geoaware} & \xmark & 95.0 & \textbf{100} & \underline{99.0} & 93.0 & 96.8 & \multicolumn{8}{c}{--} \\
\midrule
\textit{WAM-based} \\
Motus~\citep{bi2026motus} & \cmark & 96.8 & \underline{99.8} & 96.6 & 97.6 & 97.7 & \multicolumn{8}{c}{--} \\
4D-WAM~\citep{yang20264d} & \cmark & 98.8 & 99.5 & 98.6 & 97.4 & \underline{98.6} & 79.2 & 45.2 & 64.3 & 90.6 & 94.3 & 57.7 & 69.1 & 71.0 \\
GAM~\citep{han2026geometric} & \cmark & 98.6 & 99.6 & 98.6 & 94.6 & 97.6 & 79.1 & \textbf{83.1} & 70.0 & 84.8 & \textbf{97.2} & \textbf{94.3} & \textbf{95.3} & \textbf{85.5} \\
VGA~\citep{song2026robotic} & \xmark & 99.0 & 99.6 & 98.6 & 95.0 & 98.1 & \multicolumn{8}{c}{--} \\
Fast-WAM~\citep{yuan2026fast} & \xmark & 98.2 & \textbf{100} & 97.0 & 95.2 & 97.6 & 61.4 & 16.5 & 44.5 & 67.0 & 79.9 & 52.6 & 38.2 & 49.9 \\
OpenWAM-Alpha~\citep{wang2026openwam} & \cmark & \textbf{99.6} & 99.6 & \textbf{99.8} & \textbf{98.2} & \textbf{99.3} & 77.5 & 33.8 & \underline{76.1} & 88.0 & \underline{97.0} & 87.1 & 39.8 & 69.2 \\
\midrule
\textbf{GC-WAM (Ours)} & \xmark & \underline{99.4} & 99.4 & 98.2 & 97.0 & 98.5 & \underline{83.7} & \underline{70.9} & 64.1 & \underline{94.1} & 92.3 & 68.9 & \underline{84.3} & 79.7 \\
\textbf{GC-WAM (Ours)} & \cmark & 98.2 & 99.6 & 97.8 & \underline{98.0} & 98.4 & \textbf{84.3} & 63.3 & \textbf{81.2} & \textbf{95.4} & 96.7 & 80.7 & 78.7 & \underline{82.3} \\
\bottomrule
\end{tabular}
}
\end{center}
\end{table*}

\subsubsection{RoboTwin Results}
\label{sec:robotwin_results}

On RobotTwin~\citep{chen2025robotwin} (\cref{tab:robotwin_overall}), GC-WAM reaches \textbf{85.4\%} C2C from scratch and \textbf{88.5\%} C2C with pre-training (C2R: \textbf{4.7\%} $\to$ \textbf{27.5\%}; average \textbf{58.0\%}). OpenWAM-Alpha remains strongest (\textbf{89.4}/\textbf{48.7}/\textbf{69.0})~\citep{wang2026openwam}: its pretraining corpus contains relatively limited single-arm data, constraining it on single-arm LIBERO but matching RobotTwin's dual-arm setting. Our objectives thus add value on top of this initialization for single-arm manipulation but do not surpass it on RobotTwin; integrating them into large-scale embodied pretraining is a natural next step.

\begin{table}[t]
\caption{Results on \textbf{RobotTwin 2.0}~\citep{chen2025robotwin} (\% success rate). All models are trained using clean data only. \textbf{Bold} indicates the best performance; \underline{underlined} indicates the second best. OpenWAM-Alpha results are taken from \citet{wang2026openwam}.}
\label{tab:robotwin_overall}
\begin{center}
\small
\resizebox{\linewidth}{!}{
\begin{tabular}{l|c|c c|c}
\toprule
\textbf{Method} & \textbf{Embodied PT.} & \textbf{C2C} & \textbf{C2R} & \textbf{Average} \\
\midrule
\textit{VLA-based} \\
GR00T-N1.7~\citep{nvidia2025groot} & \cmark & 43.6 & 20.7 & 32.2 \\
$\pi_{0.5}$~\citep{intelligence2025pi_} & \cmark & 68.5 & \underline{46.0} & 57.3 \\
Abot-M0~\citep{yang2026abot} & \cmark & 70.7 & 36.0 & 53.4 \\
StarVLA~\citep{community2026starvla} & \xmark & 58.1 & 10.6 & 34.3 \\
\midrule
\textit{WAM-based} \\
Lingbot-VA~\citep{li2026causal} & \cmark & 80.7 & 34.6 & 57.7 \\
4D-WAM~\citep{yang20264d} & \cmark & 81.5 & 41.8 & \underline{61.7} \\
Fast-WAM~\citep{yuan2026fast} & \xmark & 70.2 & 1.2 & 35.7 \\
OpenWAM-Alpha~\citep{wang2026openwam} & \cmark & \textbf{89.4} & \textbf{48.7} & \textbf{69.0} \\
\midrule
\textbf{GC-WAM (Ours)} & \xmark & 85.4 & 4.7 & 45.1 \\
\textbf{GC-WAM (Ours)} & \cmark & \underline{88.5} & 27.5 & 58.0 \\
\bottomrule
\end{tabular}
}
\end{center}
\end{table}

%
%
%

\subsection{Ablation Studies}
\label{sec:ablation}

We organize the ablation analysis around three questions: what to learn (Q1), how to train it (Q2), and what each component contributes (Q3). 
Unless otherwise noted, all ablation variants are trained from scratch (i.e., without embodied pre-training) under identical initialization and data.

\paragraph{Q1: Does the target modality matter?}
\cref{tab:ablation_rgb2depth} compares three target modalities for the video expert---\textbf{RGB} (Fast-WAM), \textbf{RGB-Depth}, and \textbf{Depth} (our base configuration, M0 in \cref{tab:ablation_geo})---under Fast-WAM's \emph{single-stage} joint recipe or our \emph{two-stage} curriculum. Only the RGB single-stage row is a public checkpoint (\cref{sec:exp_baselines}); all other variants are trained by us.

\begin{table}[t]
    \caption{\textbf{LIBERO Plus}~\citep{fei2025libero} ablation of target modalities and training strategies (\% success rate). \cmark: modality used as supervision target. The first row is Fast-WAM's RGB supervision (public checkpoint; other cells trained by us); the last row (depth only) is our adopted configuration. \textbf{Single-stage}: Fast-WAM's joint recipe throughout. \textbf{Two-stage}: video-only supervision first, then joint video--action (\cref{sec:train_infer}). All variants are trained \emph{without} geometric consistency.}
    \label{tab:ablation_rgb2depth}
    \begin{center}
    \footnotesize
    \begin{tabular}{c c|c c}
    \toprule
    \multicolumn{2}{c|}{\textbf{Target Modality}} & \multicolumn{2}{c}{\textbf{Training Strategy}} \\
    \cmidrule(lr){1-2}\cmidrule(lr){3-4}
    \textbf{RGB} & \textbf{Depth} & \textbf{Single-stage} & \textbf{Two-stage} \\
    \midrule
    \cmark & & 49.9 & 73.9 \\
    \cmark & \cmark & 47.3 & 66.8 \\
    & \cmark & 46.7 & \textbf{75.0} \\
    \bottomrule
    \end{tabular}
    \end{center}
\end{table}

\textbf{The gain mainly comes from two-stage training.} Modality alone does not help: under single-stage training \textbf{Depth} falls below \textbf{RGB} (\textbf{46.7\%} vs.\ \textbf{49.9\%}), and \textbf{RGB-Depth} likewise degrades (\textbf{47.3\%}). The two-stage curriculum lifts every modality substantially (\textbf{RGB}: \textbf{+24.0\,pp}; \textbf{RGB-Depth}: \textbf{+19.5\,pp}; \textbf{Depth}: \textbf{+28.3\,pp}), so the improvement stems mainly from \emph{decoupling} geometric representation learning from action learning, not from the modality swap. Depth benefits most and yields the best configuration (\textbf{75.0\%}).

\textbf{Why Depth over RGB-Depth.} \textbf{RGB-Depth} underperforms pure \textbf{Depth} (\textbf{66.8\%} vs.\ \textbf{75.0\%}, even below pure \textbf{RGB}'s \textbf{73.9\%}): the RGB objective pulls the video expert back toward appearance-centric features and dominates early optimization, while its future rollout is never consumed at inference---training burden without deployment benefit. We therefore adopt \textbf{Depth} throughout.

\paragraph{Q2: Is two-stage training necessary?}
\cref{tab:ablation_stages} compares our two-stage geometry-first curriculum (\cref{sec:train_infer}; 20k\,+\,20k steps) against unmatched- and budget-matched joint-only baselines.

\begin{table}[t]
    \caption{\textbf{LIBERO Plus}~\citep{fei2025libero} ablation of the two-stage training strategy (\% success rate). Stage~1 (20k steps): video (depth) supervision only, with geometric consistency and \emph{no action supervision}. Stage~2 (20k steps): joint video--action supervision, retaining geometric consistency. \textbf{Bold}: best.}
    \label{tab:ablation_stages}
    \begin{center}
    \footnotesize
    \begin{tabular}{l|c}
    \toprule
    \textbf{Training Paradigm} & \textbf{Avg.} \\
    \midrule
    Joint-only from scratch (20k steps) & 60.8 \\
    Joint-only from scratch (40k steps) & 63.4 \\
    \midrule
    \textbf{Stage~1\,+2 (20k\,+\,20k steps)} & \textbf{79.6} \\
    \bottomrule
    \end{tabular}
    \end{center}
\end{table}

Joint training reaches only \textbf{60.8\%} (20k) and \textbf{63.4\%} (40k, budget-matched) versus \textbf{79.6\%} for Stage\,1+2 (\textbf{+18.8\,pp}), ruling out extra steps as the source of the gain. Action gradients interfere with the video expert's early optimization; the \textbf{geometry-first curriculum} first establishes geometry-grounded representations without action gradients, then adds action supervision on this stable foundation. \textbf{Two-stage training is therefore necessary:} decoupling geometric representation learning from action learning is critical for robust 3D understanding and precise action learning.

\paragraph{Q3: What does each component contribute?}
\cref{tab:ablation_geo} progressively introduces perturbed-view supervision and bidirectional geometric consistency, reporting the three categories defined in \cref{sec:libero_results} to characterize \emph{where} each component helps.

\begin{table}[t]
    \caption{\textbf{LIBERO Plus}~\citep{fei2025libero} ablation of key components (\% success rate), aggregated over the three categories defined above (\textbf{Spatial Geometry}: Camera, Robot, Layout; \textbf{Visual Appearance}: Light, Background, Sensor; \textbf{Language}); each reports the weighted average over its members. \textbf{Origin VA}/\textbf{Perturb VA}: per-view video (future-depth) and action supervision on the origin/perturbed stream. \textbf{Geo}: bidirectional geometric consistency. \textbf{Dim}: consistency embedding dimension (``--'': not applicable). All variants use our two-stage strategy under the same budget. \textbf{Bold}: best.}
    \label{tab:ablation_geo}
    \begin{center}
    \footnotesize
    \setlength{\tabcolsep}{4pt}
    \resizebox{\linewidth}{!}{
    \begin{tabular}{l|c c c|c|c c c c}
        \toprule
        \textbf{Method} &
        \textbf{Origin VA} &
        \textbf{Perturb VA} &
        \textbf{Geo} &
        \textbf{Dim} &
        \textbf{Spatial Geo.} $\uparrow$ &
        \textbf{Visual App.} $\uparrow$ &
        \textbf{Language} $\uparrow$ &
        \textbf{Avg.} $\uparrow$ \\
        \midrule
        M0
        & \cmark & & & -- & 64.9 & 79.1 & 95.3 & 75.0 \\
        M1
        & \cmark & \cmark & & -- & 72.1 & 81.9 & \textbf{96.1} & 79.5 \\
        M2
        & \cmark & & \cmark & 64 & 69.4 & \textbf{84.8} & 91.7 & 78.7 \\
        M3
        & \cmark & \cmark & \cmark & 64 & 72.2 & 82.8 & 94.5 & 79.6 \\
        \midrule
        M4
        & \cmark & \cmark & \cmark & 128 & \textbf{72.9} & 82.3 & 94.1 & \textbf{79.7} \\
        \bottomrule
    \end{tabular}
    }
    \end{center}
\end{table}

\cref{tab:ablation_geo} reveals a clear division of labor. \textbf{Multi-view supervision drives spatial-geometric robustness} (M0$\to$M1: Spatial \textbf{+7.2\,pp}, dominated by \textbf{+28.3\,pp} on Camera)---directly supervising the perturbed stream provides view-specific adaptation no regularizer can substitute. \textbf{Cross-view consistency improves appearance and geometry simultaneously} (M0$\to$M2: Visual \textbf{+5.7\,pp}, Spatial \textbf{+4.5\,pp}) despite the perturbed view entering training only through the consistency signal. \textbf{Combining both (M3) is most balanced} (Spatial \textbf{72.2}, Avg \textbf{79.6}). \textbf{Scaling $d_c$ from 64 to 128 (M4)} lifts Spatial to \textbf{72.9} and the average to \textbf{79.7}. In short, multi-view supervision determines \emph{where} the model learns and consistency \emph{what} is shared across views, the latter needing sufficient embedding capacity.




\section{Conclusions}

We presented \textbf{GC-WAM}, a world-action model that replaces RGB video prediction with \textbf{metric depth prediction} to learn \textbf{world-consistent geometric representations} for robot manipulation. Our key insight is that a robust representation should capture viewpoint-invariant world dynamics, since the required action remains unchanged regardless of camera viewpoint. GC-WAM realizes this through metric-depth future prediction, calibrated cross-view consistency, and a geometry-first curriculum. Experiments on LIBERO Plus show \textbf{+29.8\,pp} over the RGB baseline (\textbf{82.3} with embodied pre-training) and \textbf{85.4\%} Clean2Clean on RobotTwin, confirming that depth-supervised, cross-view-consistent representations provide a stronger foundation for manipulation. \textbf{Different Views, Same World.}




\section{Limitations}
\label{sec:limitations}

Our implementation builds on Fast-WAM~\citep{yuan2026fast}; even with embodied pre-training, the gain on our base configuration is modest (\textbf{75.0} $\to$ \textbf{76.0}). We attribute this to a modality mismatch: current backbones are video generation models fine-tuned on RGB-space robot data, which inherently cover rich color and texture cues, whereas our method relies on \emph{geometric} prediction that has not been fine-tuned with large-scale embodied data. Shifted performance consequently still trails the strongest foundation-model-based systems (e.g., OpenWAM-Alpha reaches 69.0 average on RobotTwin vs.\ our 58.0, \cref{tab:robotwin_overall}). Fine-tuning geometric prediction on broader 3D data is a natural next step, and our geometry-first objectives offer a ready-made recipe for such adaptation.

\section*{LLM Usage Statement}

Large language models were used as writing assistants during the preparation of this manuscript, primarily for drafting, editing, polishing, and organizing the presentation of the text. All technical ideas, method designs, experimental results, and conclusions are the authors' own; the LLM did not generate experimental data or analytical claims. The authors have reviewed and take full responsibility for the entire content of this paper.

{
    \small
    \IfFileExists{ieeenat_fullname.bst}
      {\bibliographystyle{ieeenat_fullname}}
      {\IfFileExists{IEEEtran.bst}
        {\bibliographystyle{IEEEtran}}
        {\bibliographystyle{unsrtnat}}}
    \bibliography{main}
}


\end{document}